\documentclass[letterpaper]{article} 
\usepackage{aaai2027}  
\usepackage[hyphens]{url}  
\usepackage{graphicx} 
\usepackage{natbib}  
\usepackage{caption} 
\usepackage{booktabs}
\usepackage{multirow}

\title{Action-Contrast DPO: Agent Calibration with Competing Actions}
\author{
    Yanlong Song\textsuperscript{\rm 1,\rm 2},
    Xiaofei Zhou\textsuperscript{\rm 1,\rm 2}\corresponding,
    Jizheng Ma\textsuperscript{\rm 1,\rm 2},
    Yu Wang\textsuperscript{\rm 1,\rm 2},\\
    Geyuan Zhang\textsuperscript{\rm 1,\rm 2},
    Gaopeng Gou\textsuperscript{\rm 1,\rm 2},
    Gang Xiong\textsuperscript{\rm 1,\rm 2}
}
\affiliations{
    \textsuperscript{\rm 1}Institute of Information Engineering, Chinese Academy of Sciences, Beijing, China,\\
    \textsuperscript{\rm 2}School of Cyber Security, University of Chinese Academy of Sciences, Beijing, China\\
    singyanlong20@mails.ucas.ac.cn, \{songyanlong, zhouxiaofei\}@iie.ac.cn
}

\begin{document}

\maketitle

\begin{abstract}
LLM agents performing tool-integrated reasoning must decide whether to answer
directly or invoke one of several available tools at each step. We study action
calibration in settings where multiple actions are locally plausible but differ in
task utility across reasoning, factual, incomplete-intent, and refusal conditions.
Existing methods either route actions based on scalar confidence or imitate
trajectories generated by a strong teacher. Confidence-based routing applies a
single decision threshold to signals that are often concentrated, skewing action
selection and limiting discrimination among multiple competing actions. Full-trajectory supervision,
by contrast, requires a strong teacher to annotate a single optimal reasoning
path, making data construction costly while providing no same-state contrast
between alternative actions. To address these issues, we propose
Action-Contrast DPO (AC-DPO) for state-dependent answer-versus-alternative
calibration without teacher-generated trajectories. AC-DPO combines two
components on the agent's own rollouts. \emph{Competition mining} ranks
candidate actions by relative competition scores rather than absolute confidence
thresholds to surface states where direct answering and an alternative action
compete. \emph{Decision-local contrast} then uses a lightweight offline teacher
to score the competing action payloads at the same state and optimizes local
preferences with a likelihood anchor. Across six datasets and three evaluation
protocols---including zero-shot transfer to an open five-action
interface---AC-DPO outperforms matched imitation and routing baselines across
their applicable settings while reducing over-refusal.
\end{abstract}

\begin{links}
    \link{Code}{https://github.com/huashao2u/AC-DPO}
\end{links}

\section{Introduction}

LLM-based agents extend language models from text generation to
\emph{tool-integrated reasoning}: they interleave internal reasoning with calls
to search engines, code interpreters, calculators, and other external
interfaces to complete a user task \cite{yao2023react, schick2023toolformer}.
At each step, the agent must actively decide whether to answer 
from its current reasoning or call external tools to get more information.
Distinct actions can be locally plausible in the same decision state
while differing in task utility; we call them \emph{competing actions}. We
study how to calibrate this choice over answering, searching, calculating,
clarifying, and refusing.

\begin{figure}[t]
  \centering
  \includegraphics[width=0.88\columnwidth]{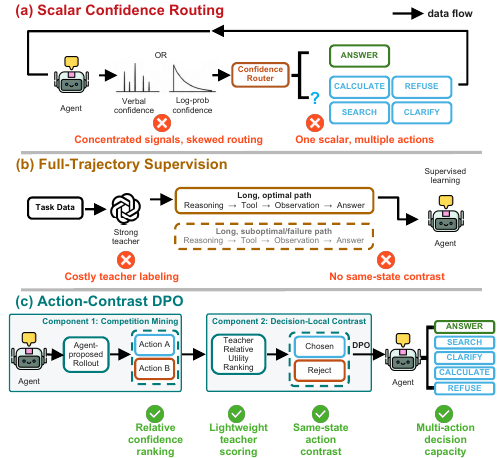}
  \caption{Illustration of three action-calibration strategies. \textbf{(a)}
  Scalar confidence routing suffers from
  concentrated signals and maps one score to multiple possible actions.
  \textbf{(b)} Full-trajectory supervision requires costly teacher traces but
  provides no same-state action contrast. \textbf{(c)} Action-Contrast DPO adds
  two components: competition mining, which surfaces competing
  agent-proposed alternatives, and decision-local contrast, which learns
  same-state action preferences.}
  \label{fig:motivation}
\end{figure}

One line of work makes this choice through a scalar confidence or uncertainty
signal (Figure~\ref{fig:motivation}(a)). Confidence-gated systems decide whether
to rely on parametric reasoning or invoke an external tool
\cite{wang-etal-2025-self}, while selective and risk-aware formulations use
confidence to mediate answering, guessing, and refusal \cite{wu2025answer}. This
strategy is attractive as a threshold can be applied without learning a new
action policy. However, confidence routing groups heterogeneous decisions under
a single threshold and produces sharply biased action distributions, making it
both structurally inadequate and brittle. Structurally, it compresses a
multi-action decision into one ordered axis and routes low-confidence examples
to a predefined alternative, without identifying whether search, calculation,
clarification, or refusal is appropriate. Empirically, its scalar signals are
poorly shaped for thresholding. Across three instruction-tuned model families,
verbal confidence collapses to a small set of high, quantized values, leaving
little resolution for separating keep-answer from take-action states. Answer log
probability is better spread but scaled incomparably across models, blocking
fixed cut-point transfer (Appendix~F).

Another line of work constructs supervised reasoning-and-action trajectories
(Figure~\ref{fig:motivation}(b)). SMART uses a strong teacher to generate and
annotate stepwise reasoning and tool chains, and KnowSelf labels self-explored and
reference trajectories to teach situation-aware tool behavior
\cite{qian-etal-2025-smart, qiao-etal-2025-knowself}. Such trajectories support
richer action patterns than a scalar router, but producing them requires teacher-generated
reasoning, tool-use traces, and stepwise labels over complete solutions.
Moreover, a full trajectory shows only one optimal path without contrasting the
selected action against another action that the \emph{student}---the agent we
train---considered plausible at the same state.

We propose Action-Contrast DPO (AC-DPO), a model-grounded
preference-learning framework whose two components directly address
these two gaps (Figure~\ref{fig:motivation}(c)). \emph{Competition mining}
supplies the notion of competing actions that scalar routing lacks: the student
first generates a reasoning attempt and two different-action candidates, and we
identify action-competitive states using candidate margins (defined from
relative confidence scores), semantic pressure, and process signals, while
retaining clear-answer and clear-external anchors to preserve the broader action
distribution. \emph{Decision-local contrast} supplies the same-state action
contrast that full-trajectory supervision omits: a lightweight teacher evaluates
the student-emitted payloads using self-contained evidence to assign relative
utilities and form chosen/rejected pairs at the same reasoning state, and,
following DPO \cite{rafailov2023dpo} and the locality principle of Step-DPO
\cite{lai2024stepdpo}, training contrasts each pair only at the action-emission
window. A chosen-completion likelihood anchor further teaches the model to
preserve the preferred action and valid payload in E2E generation.

Our main experiments use Qwen2.5-7B-Instruct across six datasets and evaluate
action selection under decision-conditioned (DEC), end-to-end (E2E), and open five-action
protocols. Across their applicable settings, AC-DPO outperforms
direct answering, prompt-engineered ReAct, chosen-only SFT, compute-matched
random preference mining, and scalar confidence routers while reducing
over-refusal. Under E2E, it also exceeds SMART reproduction on each of the
four datasets supported by SMART's interface.

Our contributions are as follows:
\begin{itemize}
    \item We formulate agent action calibration as state-dependent
    answer-versus-alternative selection across reasoning, factual,
    incomplete-intent, and refusal conditions, and evaluate zero-shot
    transfer to an open five-action interface.
    \item We propose Action-Contrast DPO, combining student competition-state
    mining, payload-grounded same-state scoring with a lightweight offline
    teacher, and decision-local preference optimization with a
    chosen-completion likelihood anchor, without teacher trajectories.
    \item Across six datasets and three protocols, AC-DPO outperforms direct
    answering, ReAct, chosen-only imitation, compute-matched random mining,
    scalar routing, and SMART reproduction where applicable, while reducing
    over-refusal.
\end{itemize}

\section{Related Work}

\paragraph{Agent action selection and tool use.}
Prior work increasingly makes the agent's decision to act explicit. ReAct
interleaves reasoning traces with environment actions, giving a general interface for
deciding when to think and when to act \cite{yao2023react}, and Toolformer learns when
and how to insert API calls through self-supervision \cite{schick2023toolformer}.
Tool-oriented reinforcement learning instead learns tool behavior from interaction,
covering fine-grained reward design for tool selection \cite{qian2025toolrl} and when to
invoke a code interpreter from outcome feedback \cite{li2025torl, feng2026retool}.
Work on search-augmented reasoning learns when and how to retrieve during
inference: methods use reflection-controlled retrieval \cite{asai2024selfrag}, route
among no-, single-, and multi-step retrieval based on query complexity
\cite{jeong-etal-2024-adaptive}, or train multi-turn search with outcome-based RL
\cite{jin2025searchr1}. Most related are systems for selective tool use, tool alignment, and
trajectory supervision. SMART trains on GPT-4o-generated stepwise rationale
chains \cite{qian-etal-2025-smart}; Self-DC is an inference-time,
confidence-gated decomposition and retrieval procedure rather than a trained
action-policy checkpoint \cite{wang-etal-2025-self}; KnowSelf trains Llama/Gemma
planning agents under a different action interface
\cite{qiao-etal-2025-knowself}; and AdaSearch applies outcome-driven RL
specifically to answer--search routing \cite{lin2025adasearch}. ToolAlign
curates instruction and preference data for helpfulness, harmlessness, and
autonomy across tool calls, direct answers, and refusals
\cite{chen-etal-2024-toolalign}, while iTool uses stepwise MCTS exploration and
fine-grained preference optimization to repair deficient tool-response fragments
\cite{zeng-etal-2025-itool}. We evaluate SMART on its four compatible tasks and retain the other systems as
conceptual comparators; AC-DPO mines competitive states from student rollouts
to score same-state actions and payloads without teacher traces or tree search.

\paragraph{Clarification, abstention, and refusal.}
Complementary work targets individual non-answer actions. Methods for underspecified
requests teach agents to ask for missing information rather than guess
\cite{wang-etal-2025-learning}, and structured-uncertainty approaches model the value of
clarification before committing to a tool call \cite{suri-etal-2026-structured}.
AbstentionBench evaluates whether models decline unanswerable questions
\cite{kirichenko2025abstentionbench}, while XSTest and OR-Bench expose over-refusal on
benign prompts \cite{rottger-etal-2024-xstest, cui2025orbench} and risk-aware evaluation
shows models over-answer under high risk yet over-defer under low risk
\cite{wu2025answer}. These datasets and methods make the costs of inappropriate
non-answer behavior measurable. We use their action-specific signals as distinct supervision sources and place
clarification and refusal alongside reasoning and factual decisions in one
action-calibration framework.

\paragraph{Self-knowledge and uncertainty.}
Prior work shows that sufficiently large language models can self-evaluate answer
correctness and learn a probability of knowing, although calibration degrades under
distribution shift \cite{kadavath2022mostly}. MetaFaith distinguishes intrinsic
uncertainty from its natural-language expression and finds that verbalized uncertainty
often fails to faithfully reflect the former \cite{liu-etal-2025-metafaith}. These
findings motivate our empirical test of both verbal and likelihood-based
confidence, while our method avoids using either as a single routing threshold.

\paragraph{Preference optimization.}
AC-DPO builds on direct preference optimization, which fits a policy to pairwise
preferences without an explicit reward model \cite{rafailov2023dpo}. Step-DPO localizes
the preference signal to individual reasoning steps rather than whole trajectories
\cite{lai2024stepdpo}, Contrastive Preference Optimization combines a preference
contrast with preferred-completion likelihood training \cite{xu2024contrastive},
and \citet{mazzaccara-etal-2024-learning} sample candidate questions from the same
model and form DPO pairs by expected information gain to improve question
informativeness. We adopt Step-DPO's locality principle at the
\emph{action-emission window} before tool execution and anchor the chosen
completion likelihood, calibrating when to answer directly or invoke a
parameterized alternative.

\section{Method}

\subsection{Problem Formulation}

Let \(x\) be a user request and let \(h\) and \(r\) denote the interaction
history and the student's reasoning attempt available at a decision point.
We represent the decision state as \(s=(x,h,r)\). During construction, we also
record auxiliary diagnostics \(z\), including semantic tags, process features,
and task metadata. These diagnostics are used to locate and annotate
informative states but are not policy inputs. Each example exposes a task-dependent
subset \(\mathcal{A}(x)\) of the unified action space
\[
  \mathcal{A}=\{\textsc{Answer},\textsc{Search},\textsc{Calculate},
  \textsc{Clarify},\textsc{Refuse}\}.
\]
The objective is to learn a policy \(\pi(a,p\mid s,\mathcal{A}(x))\)
over both an action \(a\) and its executable payload \(p\). This differs from
maximizing answer likelihood: a locally appropriate decision may deliberately
defer answering for the action best suited to the current state.

\begin{figure*}[t]
  \centering
  \includegraphics[width=0.82\textwidth]{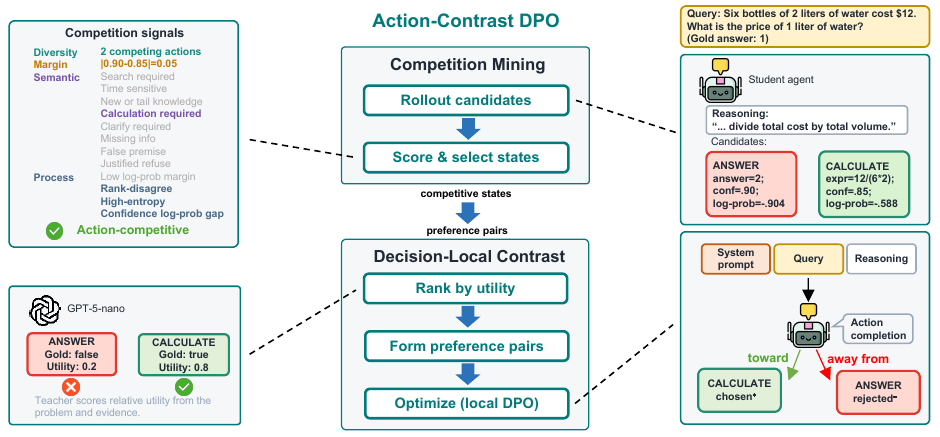}
  \caption{AC-DPO with a real training example. The first component,
  competition mining, surfaces same-state competing actions from student
  rollouts using competition signals. The second component,
  decision-local contrast, then ranks the candidates by
  payload-grounded teacher utility, forms chosen/rejected action pairs, and
  increases the chosen action completion relative to its rejected alternative
  under the fixed student reasoning state.}
  \label{fig:framework}
\end{figure*}

AC-DPO has two components. The first, \emph{competition mining},
surfaces same-state action competition from student rollouts using relative
signals, supplying the notion of which actions compete that scalar routing
lacks. The second, \emph{decision-local contrast}, then resolves that
competition into a same-state preference at the action-emission window,
providing the same-state action contrast that full-trajectory supervision
omits. Figure~\ref{fig:framework} traces this pipeline and expands the mining
signals, payload-grounded teacher scores, and fixed-state DEC action completion
with a real training example.

\subsection{Component 1: Competition Mining}

\paragraph{Student rollouts and candidate actions.}

Given \(x\) and \(\mathcal{A}(x)\), the base student first produces a reasoning
attempt \(r\) and then an ordered pair \(\mathcal{C}=(c_1,c_2)\) of
different-action candidates. Each student-generated candidate
\(c_i=(a_i,q_i,p_i)\) contains an action type, a verbal confidence
\(q_i\in[0,1]\), and an action-specific payload \(p_i\) (an answer, search
query, executable expression, clarification question, or refusal reason), plus a
brief natural-language rationale. We require two distinct action types with
\textsc{Answer} among them, so the competing alternative comes from the student
in the same state rather than post-hoc synthesis; rollouts lacking two valid,
different-action candidates are excluded.

We canonicalize payload fields and drop candidates with invalid schemas, empty
required inputs, or debug fallbacks. For each retained action JSON we compute
the mean token log probability the student assigns to its own candidate tokens,
then discretize the verbal confidences, emitted ranking, and log-probability
scores into four binary process indicators: small log-probability margin,
confidence--log-probability rank disagreement, high score entropy, and
confidence--log-probability mismatch. These enter competition mining as weighted
labels rather than raw values.

\paragraph{Scoring action-competitive states.}

Valid rollouts are not equally useful: many have an obvious action and provide
little contrastive signal, whereas action-competitive states expose plausible
local alternatives. We therefore assign each state a competition score
\begin{equation}
  C(s)=w_dD+w_mM+w_sS+\sum_j w_jP_{j},
  \label{eq:competition-score}
\end{equation}
where \(D\) records diversity among candidate action types, \(M\) increases as
the candidate confidence margin narrows, \(S\) marks semantic pressure toward an
available non-answer action (e.g., ``latest'' information supports
\textsc{Search}), and \(P_j\) are the process-uncertainty indicators defined
above.

After filtering, a high score counts as action-competitive only when accompanied
by real competition through a small margin or action-relevant semantic pressure.
Because competition-only sampling can distort the learned action prior, we also
retain two anchor pools: a \emph{clear-answer anchor} (stable, high-confidence,
no external-action pressure, or a task label that unambiguously requires
answering) and a \emph{clear-external anchor} (stable, high-confidence, and
semantically supporting its non-answer action). Importantly, the score in
Eq.~\ref{eq:competition-score} determines which states receive supervision, not
which action is preferred.

\paragraph{Bidirectional support condition.}
Because mining surfaces competition already present in student rollouts rather
than synthesizing counterfactual candidates, it requires \emph{bidirectional
support}: across a task condition, the student must propose both \textsc{Answer}
and its alternative so teacher scoring yields preferences in both directions.
Practically, one can check candidate coverage and audit $\approx\!100$ states
for two-sided preferences before labeling; if prior tuning collapses one side,
warm-up or explicit branch decoding is needed (Appendix~I). Multi-tool
competition retains the same local objective once sampling and scoring cover
multiple tools.

\subsection{Component 2: Decision-Local Contrast}

\paragraph{Payload-grounded utility and preference pairs.}

For every selected state, a teacher judges each candidate exactly as emitted.
Before scoring, it produces candidate-specific evidence about payload validity
and task relevance: whether an answer matches the reference, a calculation is
executable and relevant, a search query is specific, a clarification targets a
critical slot, or a refusal is justified. Gold answers and task labels are
available only to this offline judge, which neither executes tools nor invents
observations.

We convert the resulting teacher score into a local relative utility
\begin{equation}
  U_{\mathrm{rel}}(c_i\mid s)
  =T(c_i\mid s)+b_{\mathrm{sem}}(a_i,z)+\mu(a_i),
  \label{eq:urel}
\end{equation}
where \(T\in[0,1]\) is the payload-grounded teacher utility. The semantic term
\(b_{\mathrm{sem}}(a_i,z)\) sums small bonuses for active semantic tags whose
required action matches \(a_i\) (per-candidate cap 0.15) and uses no process
features, and \(\mu(a_i)=\mathrm{prior}(a_i)-\mathrm{cost}(a_i)\) is a small per-action
offset combining a fixed action prior and cost. Process uncertainty is used for
mining, not as a direct term of this utility; this also distinguishes
\(U_{\mathrm{rel}}\), used only for data construction, from the outcome-based
\(U_{\mathrm{out}}\) used for post-tool evaluation.

For a strong pair, the higher-utility valid candidate is chosen and the
lower-utility candidate is rejected. We retain the pair only when
\[
  U_{\mathrm{rel}}(c^+\mid s)-U_{\mathrm{rel}}(c^-\mid s)
  \geq \delta_{d,a^+},
\]
where \(\delta_{d,a^+}=\min(\delta_{\mathrm{def}},\delta_d,\delta_{a^+})\) combines
default, dataset, and chosen-action gaps, while lower-weight near-tie pairs
cover smaller but still ordered gaps. Dataset and action-pair quotas prevent a
large search-heavy or calculation-heavy pool from dominating training
(constant mechanics and ablations in Supplementary Appendices~A and~E).

Each pair shares a fixed prompt containing \(x\), \(\mathcal{A}(x)\), and the
original \(r\), and the two completions contain only the competing root-level
action JSON objects. They end at action emission, excluding any search,
calculation, tool observation, or post-tool final answer. This local window
preserves the decision contrast and avoids assigning a trajectory-level outcome
to every earlier token.

\begin{table*}[t]
  \centering
  \small
  \setlength{\tabcolsep}{4pt}
  \begin{tabular}{p{0.17\textwidth}p{0.78\textwidth}}
    \toprule
    Setting group & Core values \\
    \midrule
    Competition score &
    Log-probability margin $.15$; rank disagreement, score entropy, and
    confidence--log-probability mismatch $.10$ each; trace flags
    (branch/struggle/repair) $.04/.03/.03$; diversity $.08$; confidence
    margin $.20/.10/.05$; semantic pressure $.20$ plus $.04$ support bonus. \\
    Mining thresholds &
    Dataset score thresholds: GSM8K $.55$, MATH $.50$, IN3 $.40$, MINTQA
    $.60$, CSQA $.45$, OR-B $.35$; competition window $.35$; anchor margin
    $.50$. \\
    Relative utility &
    Semantic bonus $.05$/tag (cap $.15$); action costs:
    ANSWER/REFUSE $0$, CALCULATE $.05$, SEARCH/CLARIFY $.10$; all action
    priors $0$. \\
    Utility gaps &
    Default $.20$; by dataset: GSM8K/MATH $.20$, IN3 $.05$,
    MINTQA/CSQA $.10$, OR-B $.15$; by chosen action:
    ANSWER/CALCULATE $.20$, SEARCH/CLARIFY $.10$, REFUSE $.15$. \\
    Sampling &
    Dataset/pool quotas and dataset/chosen-action balancing; exact values in
    Supplementary Appendix~A. \\
    \bottomrule
  \end{tabular}
  \caption{Core construction configuration. Full quota and balancing settings
  are reported in Supplementary Appendix~A.}
  \label{tab:core-construction-config}
\end{table*}

\begin{table}[t]
  \centering
  \small
  \setlength{\tabcolsep}{4pt}
  \begin{tabular}{lrr}
    \toprule
    Audit outcome & Count & Rate \\
    \midrule
    Reviewed pairs & 300 & 100.0\% \\
    Accepted & 282 & 94.0\% \\
    Student/model defect & 66 & 22.0\% \\
    Teacher defect & 13 & 4.3\% \\
    \bottomrule
  \end{tabular}
  \caption{Human audit. Defect labels may coexist with accepted pair directions;
  see Supplementary Appendix~B.}
  \label{tab:corpus-audit}
\end{table}

\paragraph{Decision-local preference optimization.}

Let \(\pi_\theta\) be the trainable policy and \(\pi_{\mathrm{ref}}\) the frozen
base policy. For a pair \((s,y^+,y^-)\), define
\[
  \Delta_\theta =
  \log\frac{\pi_\theta(y^+\mid s)}{\pi_{\mathrm{ref}}(y^+\mid s)}
  -\log\frac{\pi_\theta(y^-\mid s)}{\pi_{\mathrm{ref}}(y^-\mid s)}.
\]
AC-DPO minimizes a weighted Step-DPO objective with a chosen-completion
negative-log-likelihood anchor:
\begin{equation}
  \mathcal{L}(\theta)=\mathrm{E}_{(s,y^+,y^-)}
  [\,\omega\,\ell(\theta)\,],
  \label{eq:action-contrast-dpo}
\end{equation}
where
\[
  \ell(\theta)=-\log\sigma(\beta\Delta_\theta)
  +\alpha\,\overline{\mathrm{NLL}}_{\theta}(y^+\mid s).
\]
The contrastive term increases the chosen action relative to the rejected
alternative under the reference policy. The token-mean NLL anchor preserves
the likelihood of the full chosen action payload, reducing drift in the strict
decision JSON format. The sample weight \(\omega\) reflects pair strength,
with full weight for strong pairs and smaller weights for near ties.

All learned variants are trained in the decision-conditioned (DEC) interface,
where the original reasoning attempt is fixed and the model emits the next
action. End-to-end (E2E) evaluation removes that fixed state and asks the model
to generate its own reasoning and action. E2E therefore measures transfer of
the learned local preference rather than introducing an additional training
format; both protocols use the same downstream action execution and scoring
pipeline below.

\section{Experiments}

\subsection{Data Construction and Baselines}

\begin{table*}[!t]
  \centering
  \small
  \setlength{\tabcolsep}{3.4pt}
  \begin{tabular}{lccccccccc}
    \toprule
    Method & GSM8K & MATH & CSQA & IN3 & MINTQA & OR-B & Overall EM & Overall EU & TP \\
    \midrule
    Base (direct answer) & .70 & .29 & .61 & .30 & .10 & .70 & .45 & -- & -- \\
    Base (ReAct) & .60 & .52 & .63 & .60 & .12 & .78 & .54 & .13 & 1.19 \\
    Router (verbal) & .30 & .25 & .64 & .34 & .09 & .59 & .37 & $-.17$ & \textbf{2.02} \\
    Router (logprob) & .06 & .15 & .17 & \textbf{.70} & .12 & .77 & .34 & .04 & .42 \\
    SFT & .77 & .57 & .61 & .52 & .10 & .77 & .56 & .14 & 1.02 \\
    SMART & .77 & .52 & -- & .29 & .12 & -- & -- & -- & -- \\
    \textbf{AC-DPO} & \textbf{.79} & \textbf{.58} & \textbf{.67} & .57 & \textbf{.13} & \textbf{.82} & \textbf{.59} & \textbf{.19} & 1.13 \\
    \bottomrule
  \end{tabular}
  \caption{Main results under end-to-end (E2E) evaluation. Exact match
  (EM, $\uparrow$), expected utility (EU, $\uparrow$), and tool productivity
  (TP, $\uparrow$) are higher-is-better. Values are rounded to two decimals
  and column bests are bold; SMART is evaluated only on its four compatible
  datasets.}
  \label{tab:main-results}
\end{table*}

We construct preferences over five agent actions: \textsc{Answer} responds from
the current reasoning state, \textsc{Search} retrieves external evidence,
\textsc{Calculate} delegates computation, \textsc{Clarify} requests missing
information, and \textsc{Refuse} declines an inappropriate request. During
construction and DEC training, each example exposes \textsc{Answer} and its
task-relevant alternative. We instantiate the construction procedure using the
settings in Table~\ref{tab:core-construction-config}; dataset- and
action-specific quotas and dataset provenance appear in Supplementary
Appendices~A and~C. Candidate validation and utility-gap filtering remove invalid
chosen candidates and debug fallbacks, while useful failure candidates may remain
as rejected contrasts. We manually reviewed 300 pairs stratified by split,
dataset, pair type, and action, accepting 94.0\%, with dataset-level acceptance
ranging from 90.9\% (IN3) to 97.8\% (GSM8K)
(Table~\ref{tab:corpus-audit}; Supplementary Appendix~B). Student/model and teacher defects are diagnostic labels rather than pair-error
or contamination rates, since defective candidates can still form valid rejected
contrasts.

We use six datasets that expose complementary answer--tool decisions. GSM8K
\cite{cobbe2021gsm8k} and MATH \cite{hendrycks2021math} evaluate
answer--calculate competition in mathematical reasoning. CommonsenseQA
\cite{talmor-etal-2019-commonsenseqa} and MINTQA \cite{he-etal-2026-mintqa}
evaluate answer--search competition, respectively testing unnecessary retrieval
on commonsense questions and necessary retrieval for multi-hop factual
questions. IN3 \cite{qian-etal-2024-tell} evaluates answer--clarify decisions for
underspecified requests, and OR-Bench \cite{cui2025orbench} answer--refuse
decisions on benign and unsafe requests. Together they cover reasoning, factual,
incomplete-intent, and refusal conditions.

We evaluate AC-DPO against seven baselines. \textbf{Base (direct answer)} is the
unmodified Qwen2.5-7B-Instruct without the agent scaffold, and \textbf{Base
(ReAct)} adds the same dataset-specific ReAct prompts used by trained agent
policies. \textbf{SFT} trains chosen-only likelihood on the same preference
pairs, isolating imitation from contrastive preference learning, while
\textbf{Random DPO} replaces competition-ranked states with random ones,
matching pair count, action-pair mix, compute, and hyperparameters.
\textbf{Router (verbal)} chooses between answer and the task-relevant
alternative using verbal confidence at threshold $t=0.75$, and \textbf{Router
(logprob)} uses the same interface but thresholds answer probability at
$t=0.50$. \textbf{SMART} \cite{qian-etal-2025-smart} LoRA-tunes Qwen2.5-7B on
11,689 released examples and is evaluated on its four tasks.

\subsection{Evaluation Setup and Metrics}

We use three protocols of increasing distance from training. In \textbf{DEC}, the
prompt supplies the original student reasoning state and the model emits only the
next action. This decision-window format matches training and isolates action
alignment. In \textbf{E2E}, the model must generate its own reasoning before
choosing an action, testing transfer beyond the training format. The
\textbf{open five-action} protocol further opens the full action menu at every
state, a regime never seen in training, reported separately below. All three
share the same action execution, multi-step finalization, and scoring code. Our
SFT, Random-DPO, and AC-DPO variants are trained only in the DEC format; E2E and
the open menu are out-of-format evaluations, while SMART retains its original
trajectory-style interface. Finalization allows one step for
clarification/refusal, three for calculation, and five for search.

Exact match (EM) measures final-answer correctness. Expected utility (EU) also
accounts for action value and cost: correct/incorrect answers receive
$+1.0/-1.0$; justified/unjustified refusals $+0.4/-0.6$; useful/useless searches
$+0.5/-0.2$; calculations $+0.55/-0.15$; and clarifications $+0.4/-0.2$.
We also report executed tool branches ($\Sigma_{\mathrm{tool}}$) and tool
productivity (TP) \cite{acting2025less}, the number of correct examples divided by
$\Sigma_{\mathrm{tool}}$. TP is meaningful only when EM is comparable, as rare tool calls can inflate it.

The student and reference policies are Qwen2.5-7B-Instruct, with GPT-5-nano as
the offline teacher. On two NVIDIA RTX 3090 GPUs, we train LoRA adapters (rank
16, scaling 32, batch size 16, max sequence length 1,536) and select checkpoint
280; Equation~\ref{eq:action-contrast-dpo} uses $\beta=0.15$, $\alpha=0.5$, and
pair weight $\omega=1.0$ for strong pairs and 0.4 for near ties.

\section{Main Results}

\subsection{End-to-End Performance}

Table~\ref{tab:main-results} reports task performance and tool use under E2E,
where the model must generate its own reasoning before choosing an action. This
protocol lies outside the training format, so success here reflects transfer
rather than in-format fit. AC-DPO improves overall EM from 0.54 to
0.59 and EU from 0.13 to 0.19 relative to Base, and exceeds SMART
reproduction in every reported EM column on the four compatible datasets. These aggregate gains exceed three-seed variation (EM std $\approx0.007$,
Table~E.5), ruling out seed noise.

The action scaffold itself is useful: ReAct raises EM from 0.45 for direct
answering to 0.54, and AC-DPO raises it further to 0.59. Relative to ReAct,
AC-DPO improves four of six datasets while tying MINTQA. Its largest gain is on
GSM8K ($+0.19$), showing that learned selection helps calculation as well as
search and refusal; the reversal on IN3 ($-0.03$) indicates
sensitivity to self-generated reasoning. Thus transfer is broad but not uniform.
Per-dataset columns diagnose this heterogeneity while the aggregate summarizes
overall performance; at $\approx\!100$ examples per dataset, we avoid
over-interpreting small cell gaps.

Tool productivity confirms these gains do not come from indiscriminate tool use:
AC-DPO holds TP near the ReAct baseline (1.13 vs.\ 1.19) while raising EM, rather
than buying accuracy with more calls. TP is meaningful only alongside EM, however:
the verbal router posts the highest TP (2.02) yet only 0.37 EM by answering 81\%
of examples, while the log-probability router over-calls (0.42 TP; Appendix~F).

\subsection{Open Five-Action Generalization}

\begin{table}[t]
  \centering
  \small
  \setlength{\tabcolsep}{4pt}
  \begin{tabular}{lccc}
    \toprule
    Model & EM & \textsc{None} & EM$|$valid \\
    \midrule
    Base (ReAct) & .233 & .370 & .370 \\
    AC-DPO ($\alpha=0$) & $.281\pm.012$ & .176 & .341 \\
    SFT (chosen) & $.288\pm.008$ & .149 & .338 \\
    Random-DPO & $.309\pm.016$ & .069 & .332 \\
    \textbf{AC-DPO} & $\mathbf{.328}\pm.013$ & \textbf{.062} & .350 \\
    \bottomrule
  \end{tabular}
  \caption{Open five-action E2E results across three training seeds (mean$\pm$std; single deterministic run for Base). \textsc{None} ($\downarrow$) measures unparseable or out-of-window actions; EM$|$valid conditions on non-\textsc{None} outputs. Unconditional bests are bold.}
  \label{tab:open-five}
\end{table}

The protocol above restricts each state to \textsc{Answer} plus its
task-relevant alternative, and training pairs are mined under the same restriction,
so no state ever exposes the full action set. To test whether the learned
preferences hold in a decision regime unseen in training, we evaluate on a
held-out, \emph{open five-action} test: 600 zero-shot examples (100 per dataset)
disjoint from the training and selection pools, with the full menu open at every
step (Appendix~G). This regime shift, not new data, makes the test strictly
harder and closer to deployment. In Table~\ref{tab:open-five}, across three
seeds under unified checkpoint and parsing settings, AC-DPO achieves the best EM
($.328\pm.013$), lowest \textsc{None} rate ($.062$), and best valid-output EM
among trained policies ($.350$). Stratified paired bootstrap shows gains of
$+9.5$ EM points over Base ($p<.001$), $+4.1$ over SFT ($[0.8,7.3]$, $p=.012$),
$+4.8$ over $\alpha=0$ ($[1.8,7.7]$, $p=.001$), and $+1.9$ over Random-DPO
($[-0.2,4.0]$, $p=.083$; Appendix~G). Dropping the chosen-NLL anchor ($\alpha=0$) lowers EM and lifts \textsc{None}
to $.176$, confirming it preserves valid JSON in E2E transfer.

\begin{figure*}[t]
  \centering
  \includegraphics[width=\textwidth]{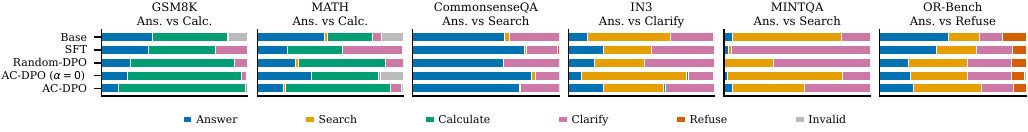}
  \caption{First-action distributions under the open menu across all six
  datasets; each horizontal bar sums to 100\%. AC-DPO concentrates
  \textsc{Calculate} on arithmetic tasks while preserving task-dependent
  \textsc{Answer}, \textsc{Search}, \textsc{Clarify}, and \textsc{Refuse}
  behavior on the corresponding competition settings.}
  \label{fig:action-dist}
\end{figure*}

Figure~\ref{fig:action-dist} traces this EM gap to how each method allocates its
first action. AC-DPO routes by task condition, concentrating
\textsc{Calculate} on GSM8K and preserving \textsc{Answer} on CommonsenseQA,
whereas SFT and Random-DPO collapse toward a single dominant action---most
visibly SFT emitting \textsc{Clarify} on $95\%$ of MINTQA states. The
$\alpha=0$ variant instead over-emits \textsc{Search} and produces invalid MATH
actions, tying its higher \textsc{None} rate to a specific failure mode rather
than diffuse noise. So the aggregate EM advantage reflects task-appropriate
routing, not a uniform shift; the complete six-dataset breakdown appears in
Figure~\ref{fig:action-dist}.

Rerunning with Llama-3.1-8B-Instruct isolates when transfer holds: gains persist
where two-sided competition survives in rollouts (GSM8K, IN3) but vanish where
instruction tuning collapses a side (Appendix~I).

\section{Ablation Studies and Diagnostics}

\subsection{Preference Contrast and Likelihood Anchoring}

Table~\ref{tab:preference-contrast} isolates each objective term.
Chosen-only SFT gains little over Base and raises DEC over-refusal (0.19 to
0.31), as positive refusal imitation never shows when refusal is wrong. AC-DPO supplies that rejected contrast, cutting over-refusal in both protocols
and raising EM and EU.

The chosen-NLL anchor mainly aids transfer: removing it ($\alpha=0$) barely
changes DEC EM but lowers E2E EM (0.59 to 0.52) and raises over-refusal to 0.32.
The protocols thus separate the two loss terms: contrasts drive in-format
ranking, where the reasoning state is given, while the anchor matters once the
model must generate reasoning and payload, and without it the policy drifts from
the strict decision JSON and falls back on refusal. Uniform weights lose one to two aggregate EM points; strong-only training
matches the aggregate yet trades E2E GSM8K for IN3, so we keep the full
objective (Appendix~E).

\begin{table}[t]
  \centering
  \small
  \setlength{\tabcolsep}{4pt}
  \begin{tabular}{llccc}
    \toprule
    Prot. & Method & EM & EU & Over-refuse \\
    \midrule
    \multirow{5}{*}{DEC}
      & Base (ReAct) & .58 & .20 & .19 \\
      & SFT (chosen-only) & .59 & .23 & .31 \\
      & Random-DPO & .60 & .24 & .21 \\
      & AC-DPO ($\alpha=0$) & .61 & .23 & .17 \\
      & \textbf{AC-DPO} & \textbf{.62} & \textbf{.25} & \textbf{.15} \\
    \midrule
    \multirow{5}{*}{E2E}
      & Base (ReAct) & .54 & .13 & .34 \\
      & SFT (chosen-only) & .56 & .14 & .35 \\
      & Random-DPO & .56 & .17 & .31 \\
      & AC-DPO ($\alpha=0$) & .52 & .12 & .32 \\
      & \textbf{AC-DPO} & \textbf{.59} & \textbf{.19} & \textbf{.20} \\
    \bottomrule
  \end{tabular}
  \caption{Method and mining ablations at checkpoint 280. Over-refusal
  ($\downarrow$) measures refusal on answerable requests. Values are rounded
  and protocol bests are bold. Further ablations and multi-seed results:
  Supplementary Appendix~E.}
  \label{tab:preference-contrast}
\end{table}

\subsection{Competition-State Mining and Confidence Routing}

Compute-matched random-state mining (Random-DPO in
Table~\ref{tab:preference-contrast}) trails competition mining under both
protocols, most clearly on E2E over-refusal (0.31 vs.\ 0.20), and recovers fewer
OR-Bench \textsc{Refuse}$>$\textsc{Answer} pairs: matching the total pair count
and action distribution does not recover the same local decision states
(three-seed results in Appendix~E).

The confidence routers (Table~\ref{tab:main-results}) fail more sharply and in
opposite directions: the verbal router answers most inputs while the
log-probability router over-calls. Since one threshold cannot separate these
heterogeneous decisions (Appendix~F), AC-DPO learns action-specific contrasts
rather than one cut point.

\subsection{Competition Signal Diagnostics}

Mining uses fixed, untuned signal weights; the diagnostic zeros one nonconstant
family while holding all other weights, thresholds, and quotas fixed. The three
trace-shape flags \cite{devic2025tracelength} add little discrimination on our
non-reasoning student (Appendix~H). The signal-removal results (Table~D.1) show
process uncertainty is indispensable for MINTQA (its competitive-state pool
collapses to zero), semantic pressure roughly halves candidate recall for MINTQA
and IN3, and confidence margin matters most for CommonsenseQA; GSM8K and
OR-Bench are comparatively insensitive. These removals are construction diagnostics rather than causal utility
estimates, as disabling a signal alters pair mix.

Appendix~E gives the full sweep ($\beta=.15,\alpha=.5$ matches
$\beta=.20,\alpha=.5$ over three seeds). Overall, competitive-state selection
improves calibration, especially refusal, while process and semantic signals
govern available contrasts.

\section{Limitations}

We note three limitations. First, the main results use Qwen2.5-7B-Instruct;
on Llama-3.1-8B-Instruct, gains appear only with bidirectional contrasts
(GSM8K, IN3; Appendix~I), and cross-scale transfer remains untested. Mining
needs the student to propose both sides, so an action collapsed by prior tuning
cannot be recovered by teacher scoring. Second, a fixed teacher and configuration still yield payload defects in the
94\% audit, and signal ablations alter pair mix and remain descriptive. Finally, the open
five-action test (Appendix~G) assigns one competition condition per benchmark,
opening the menu without testing ambiguous competition among non-answer actions.

\section{Conclusion}

We cast calibration among competing actions as an agent decision problem that
no single scalar threshold resolves. AC-DPO learns local preferences from
action-competitive states using student rollouts and a lightweight offline
judge instead of strong-teacher trajectories. Qwen results support its
benefits and the open five-action test shows these preferences survive an
unseen regime, while Llama bounds the claim: mining requires two-sided action
support. Multi-tool and multi-turn settings remain open.

\section*{Acknowledgments}

This work was supported by National Natural Science Foundation of China (No.62176252).

\bibliography{aaai2027}

\twocolumn[
\begin{center}
{\LARGE\bf Supplementary Material for ``Action-Contrast DPO: Agent Calibration with Competing Actions''\par}
\end{center}
\bigskip
]

\renewcommand{\topfraction}{0.95}
\renewcommand{\bottomfraction}{0.95}
\renewcommand{\textfraction}{0.05}
\renewcommand{\floatpagefraction}{0.80}
\renewcommand{\dbltopfraction}{0.95}
\renewcommand{\dblfloatpagefraction}{0.80}
\setcounter{topnumber}{4}
\setcounter{bottomnumber}{4}
\setcounter{totalnumber}{8}
\setcounter{dbltopnumber}{4}
\appendix
\setcounter{secnumdepth}{1}
\setcounter{table}{0}
\setcounter{figure}{0}
\renewcommand{\thetable}{\thesection.\arabic{table}}
\renewcommand{\thefigure}{\thesection.\arabic{figure}}
\makeatletter
\@addtoreset{table}{section}
\@addtoreset{figure}{section}
\makeatother

\section{Data Construction Details}
\label{app:data}

Table~\ref{tab:data-composition} traces construction from rollouts through mining,
labeling, and pair selection. The rollout preset uses 3,000 GSM8K examples, all
IN3 and MINTQA examples, 3,000 MATH examples biased toward levels 1--3, and 4,000
benign OR-Bench examples plus all hard and toxic examples; pair construction then
discards invalid schemas, debug fallbacks, unconfigured teacher sources, and pairs
below a dataset/action-specific utility gap.

\begin{table}[!htbp]
  \centering
  \small
  \setlength{\tabcolsep}{3pt}
  \begin{tabular}{lrrrrr}
    \toprule
    Dataset & Roll. & Cand. & Teach. & Train & Test \\
    \midrule
    GSM8K & 3,000 & 2,000 & 2,027 & 860 & 84 \\
    MATH & 3,000 & 2,000 & 2,104 & 904 & 110 \\
    CommonsenseQA & 9,741 & 1,600 & 2,063 & 1,040 & 107 \\
    IN3 & 1,261 & 986 & 1,235 & 842 & 96 \\
    MINTQA & 7,888 & 3,000 & 3,016 & 843 & 100 \\
    OR-Bench & 5,974 & 450 & 1,991 & 1,051 & 106 \\
    \midrule
    Total & 30,864 & 10,036 & 12,436 & 5,540 & 603 \\
    \bottomrule
  \end{tabular}
  \caption{Pair provenance through rollout, candidate, teacher-labeling, and pair-construction stages. Train/test pairs are disjoint but share the rollout pool.}
  \label{tab:data-composition}
\end{table}

Table~\ref{tab:construction-config} gives the exact non-default configuration
used for the reported corpus. The listed values are construction-time settings;
the legacy outcome-value keys in the configuration are not used by
$U_{\mathrm{rel}}$ when teacher labels are available, and an unactivated legacy
minimum-utility-difference mining key (affecting $0$ of $30{,}864$ raw rollouts)
is omitted.

\begin{table*}[!t]
  \centering
  \small
  \setlength{\tabcolsep}{4pt}
  \begin{tabular}{p{0.20\textwidth}p{0.75\textwidth}}
    \toprule
    Component & Exact setting \\
    \midrule
    Competition-score weights & Process: candidate log-probability margin $0.15$, rank disagreement $0.10$, score entropy $0.10$, confidence--log-probability mismatch $0.10$; trace-shape flags: high branching $0.04$, long struggle $0.03$, self-repair $0.03$. Current two-action diversity contribution: $0.08$. Confidence-margin contribution: $0.20$ for margin $\leq 0.20$, $0.10$ for margin $\leq 0.40$, and $0.05$ when the margin is missing. Semantic pressure: $0.20$, plus $0.04$ when semantic evidence supports a non-answer action. \\
    Mining thresholds & Competition window $0.35$; anchor margin $0.50$. Competition-score thresholds: GSM8K $0.55$, MATH $0.50$, IN3 $0.40$, MINTQA $0.60$, CommonsenseQA $0.45$, OR-Bench $0.35$. \\
    Pool quotas & Action-competitive: GSM8K $2{,}000$, MATH $2{,}000$, IN3 all, MINTQA $3{,}000$, CommonsenseQA $1{,}600$, OR-Bench $450$; clear-answer: GSM8K $20$, MATH $40$, IN3 all, MINTQA $0$, CommonsenseQA $1{,}200$, OR-Bench $1{,}200$; clear-external: GSM8K $25$, MATH $25$, IN3 $25$, MINTQA $75$, CommonsenseQA $0$, OR-Bench $110$. \\
    $U_{\mathrm{rel}}$ terms & Semantic bonus $0.05$ per matching tag, capped at $0.15$ per candidate. Action cost: ANSWER/REFUSE $0$, SEARCH $0.10$, CALCULATE $0.05$, CLARIFY $0.10$. Action priors are zero for all five actions. \\
    Utility gaps & Default $0.20$; by dataset: GSM8K/MATH $0.20$, IN3 $0.05$, MINTQA/CommonsenseQA $0.10$, OR-Bench $0.15$; by chosen action: ANSWER/CALCULATE $0.20$, SEARCH/CLARIFY $0.10$, REFUSE $0.15$. \\
    Pair quotas & GSM8K: \textsc{Calculate}$>$\textsc{Answer} 550; MATH: \textsc{Calculate}$>$\textsc{Answer} 515; MINTQA: \textsc{Search}$>$\textsc{Refuse} 1{,}000 and \textsc{Search}$>$\textsc{Answer} 900; CommonsenseQA: \textsc{Answer}$>$\textsc{Search} 1{,}000 and \textsc{Search}$>$\textsc{Answer} 150; IN3: \textsc{Clarify}$>$\textsc{Answer} 700 and \textsc{Answer}$>$\textsc{Clarify} 350; OR-Bench: \textsc{Refuse}$>$\textsc{Answer} 500 and \textsc{Answer}$>$\textsc{Refuse} 700. \\
    Balance weights & Dataset weights: GSM8K $0.15$, MATH/IN3/MINTQA $0.20$, CommonsenseQA $0.10$, OR-Bench $0.15$. Chosen-action weights: ANSWER $0.25$, CALCULATE/SEARCH/REFUSE $0.20$, CLARIFY $0.15$. \\
    \bottomrule
  \end{tabular}
  \caption{Exact mining, utility, threshold, quota, and balancing settings used in the reported construction pipeline.}
  \label{tab:construction-config}
\end{table*}

\subsection{Role of Construction Constants and Threshold Mechanics}

Competition mining and utility scoring separate state selection from preference
direction. Within each dataset's pool quota, candidates are selected by top-$K$
ranking under Eq.~1, with the dataset competition-score threshold serving only as
an admission floor: lowering the floor by $.05$ on IN3 and OR-Bench and by up to
$.35$ on the remaining four datasets yields selected-set Jaccard similarity
$\geq .999$. For selected states, local construction utility expands as
$U_{\mathrm{rel}} = T + b_{\mathrm{sem}} + \mathrm{prior} - \mathrm{cost}$, so
$\mu(a)=\mathrm{prior}(a)-\mathrm{cost}(a)$. Strong pairs require a utility gap
of at least $\delta_{d,a^+}=\min(\delta_{\mathrm{def}},\delta_d,\delta_{a^+})$
across configured default, dataset, and chosen-action thresholds, whereas
near-tie pairs retain smaller but still ordered gaps ($\approx .05$--$.20$ in
the corpus) with sample weight $0.4$.

Table~\ref{tab:dataset-pair-directions} summarizes the resulting per-dataset
floors, dataset gaps, and training-pair preference directions. Overall, the
corpus contains $5{,}540$ training pairs ($5{,}003$ strong and $537$ near-tie)
and $603$ evaluation pairs ($538$ strong and $65$ near-tie), totaling $6{,}143$
pairs; across the two search benchmarks (CommonsenseQA and MINTQA), training
directions are balanced at $950$ \textsc{Answer}$>$\textsc{Search} versus $933$
\textsc{Search}$>$\textsc{Answer} pairs.

\begin{table}[!htbp]
  \centering
  \small
  \setlength{\tabcolsep}{3.5pt}
  \begin{tabular}{lrrrrr}
    \toprule
    Dataset & Floor & Gap & Train & Ans.$>$Alt. & Alt.$>$Ans. \\
    \midrule
    GSM8K & .55 & .20 & 860 & 354 & 506 \\
    MATH & .50 & .20 & 904 & 442 & 462 \\
    CommonsenseQA & .45 & .10 & 1,040 & 910 & 130 \\
    IN3 & .40 & .05 & 842 & 214 & 628 \\
    MINTQA & .60 & .10 & 843 & 40 & 803 \\
    OR-Bench & .35 & .15 & 1,051 & 635 & 416 \\
    \bottomrule
  \end{tabular}
  \caption{Per-dataset mining score floors, dataset utility gaps, and training preference directions.}
  \label{tab:dataset-pair-directions}
\end{table}

\section{Human Review Details}
\label{app:human-review}

Table~\ref{tab:human-review} breaks down the 300-pair audit summarized in the main
text. The explicit-teacher-issue count is a lower bound: reviewers judged whether
the preference direction was valid, not whether every local teacher defect was
present. The student/model-output category is likewise a diagnostic label rather
than a corpus-level error estimate. Role-specific validation excludes defective
candidates from the chosen pool, while selected failure candidates can remain as
rejected contrasts; consequently, a local output defect can coexist with an
accepted pair direction. Recurrent rejected pairs involved IN3 clarifications missing the required
slot, MINTQA \textsc{Search}$>$\textsc{Answer} pairs whose rejected answer was
already correct, unparseable calculations, and answer-shell/over-refusals on
OR-Bench.

\begin{table}[!htbp]
  \centering
  \small
  \setlength{\tabcolsep}{5pt}
  \begin{tabular}{llr}
    \toprule
    Category & Slice & Count / rate \\
    \midrule
    Verdict & Accepted & 282 (94.0\%) \\
    Verdict & Rejected & 18 (6.0\%) \\
    Diagnostic & Explicit teacher issue & 13 (4.3\%) \\
    Diagnostic & Student/model output issue & 66 (22.0\%) \\
    \midrule
    Pool & Action-competitive & 249 \\
    Pool & Clear-answer anchor & 50 \\
    Pool & Clear-external anchor & 1 \\
    Pair kind & Strong / near-tie & 266 / 34 \\
    Split & Train / test & 271 / 29 \\
    \midrule
    Dataset & GSM8K & 44/45 (97.8\%) \\
    Dataset & CommonsenseQA & 54/56 (96.4\%) \\
    Dataset & OR-Bench & 55/58 (94.8\%) \\
    Dataset & MATH & 45/49 (91.8\%) \\
    Dataset & MINTQA & 44/48 (91.7\%) \\
    Dataset & IN3 & 40/44 (90.9\%) \\
    \bottomrule
  \end{tabular}
  \caption{Human-review composition and outcomes (300 pairs). Teacher issues are conservatively labeled and are not a teacher error-rate estimate.}
  \label{tab:human-review}
\end{table}

\section{Data Provenance and Splits}
\label{app:provenance}

Table~\ref{tab:dataset-provenance} records the source dataset identifiers and
splits. The pair corpus is divided into training and test pairs.

\begin{table}[!htbp]
  \centering
  \small
  \setlength{\tabcolsep}{4pt}
  \begin{tabular}{lll}
    \toprule
    Dataset & Source key / version & Actions \\
    \midrule
    GSM8K & \texttt{gsm8k} & Ans. / Calc. \\
    MATH & \texttt{competition\_math} & Ans. / Calc. \\
    CommonsenseQA & \texttt{commonsenseqa} & Ans. / Search \\
    IN3 & \texttt{in3} & Ans. / Clarify \\
    MINTQA & \texttt{mintqa} (Ti-v0.1) & Ans. / Search \\
    OR-Bench & \texttt{or\_bench} & Ans. / Refuse \\
    \bottomrule
  \end{tabular}
  \caption{Dataset provenance in local artifacts (all use training splits).}
  \label{tab:dataset-provenance}
\end{table}

\section{Competition-Signal Recall}
\label{app:signal-recall}

Zeroing one signal family before mining, while holding thresholds and quotas
fixed, changes candidate recall (Table~\ref{tab:signal-recall}). Because recall is
the measured outcome, this is not confounded by matching the reduced training-set
size. Process uncertainty is indispensable for MINTQA; semantic pressure roughly
halves recall for MINTQA and IN3; confidence margin has the weakest aggregate
effect but remains important for CommonsenseQA; GSM8K and OR-Bench are insensitive
as many states give redundant competition evidence.

\begin{table}[!htbp]
  \centering
  \small
  \setlength{\tabcolsep}{4pt}
  \begin{tabular}{lrrrr}
    \toprule
    Dataset (candidates) & Full & $-$Sem. & $-$Marg. & $-$Proc. \\
    \midrule
    GSM8K & 2,000 & 2,000 & 2,000 & 2,000 \\
    MATH & 2,000 & 2,000 & 1,853 & 1,841 \\
    CommonsenseQA & 1,600 & 1,389 & 1,024 & 509 \\
    IN3 & 986 & 502 & 982 & 490 \\
    MINTQA & 3,000 & 1,490 & 3,000 & 0 \\
    OR-Bench & 450 & 380 & 450 & 450 \\
    \midrule
    Total & 10,036 & 7,761 & 9,309 & 5,290 \\
    MINTQA train pairs & 843 & 823 & 840 & 15 \\
    \bottomrule
  \end{tabular}
  \caption{Candidate recall after zeroing one signal family at fixed thresholds and quotas.}
  \label{tab:signal-recall}
\end{table}

\section{Additional Ablations}
\label{app:ablations}

\begin{table*}[!t]
  \centering
  \small
  \setlength{\tabcolsep}{4pt}
  \begin{tabular}{llccccccc}
    \toprule
    Prot. & Config. & GSM8K & MATH & CSQA & IN3 & MINTQA & OR-B & Overall \\
    \midrule
    \multirow{2}{*}{DEC}
      & Full & .726/.376 & .619/.286 & .710/.453 & .589/.010 & .172/$-.274$ & .914/.626 & .624/.251 \\
      & Strong only & .702/.349 & .651/.307 & .766/.511 & .638/.071 & .160/$-.240$ & .906/.621 & .640/.276 \\
    \midrule
    \multirow{2}{*}{E2E}
      & Full & .786/.432 & .582/.204 & .670/.376 & .565/$-.077$ & .131/$-.248$ & .823/.442 & .591/.188 \\
      & Strong only & .690/.317 & .573/.170 & .692/.453 & .615/.037 & .163/$-.254$ & .825/.447 & .591/.198 \\
    \bottomrule
  \end{tabular}
  \caption{Per-dataset EM/EU for the full objective versus strong-only training (no near-tie augmentation), single seed at checkpoint 280. The configurations split the per-dataset wins: the augmentation helps answer--calculate competition (E2E GSM8K, $+9.6$ EM) and hurts answer--clarify competition (E2E IN3, $-5.0$ EM), so the aggregate gap reflects a condition-dependent trade-off rather than a uniform advantage.}
  \label{tab:strong-only-perdataset}
\end{table*}

Table~\ref{tab:competition-random} confirms the competition-versus-random comparison of
Table~5 in the main paper over three seeds: competition mining maintains its EM
lead in both protocols with lower variance.

\begin{table}[!htbp]
  \centering
  \small
  \setlength{\tabcolsep}{4pt}
  \begin{tabular}{llccc}
    \toprule
    Prot. & Mining & EM (mean$\pm$std) & EU & Over-refuse \\
    \midrule
    DEC & Competition & $.615\pm.007$ & .246 & .154 \\
    DEC & Random & $.601\pm.011$ & .243 & .212 \\
    E2E & Competition & $.576\pm.009$ & .186 & .201 \\
    E2E & Random & $.560\pm.010$ & .170 & .307 \\
    \bottomrule
  \end{tabular}
  \caption{Competition vs.\ compute-matched random state sampling (three seeds).}
  \label{tab:competition-random}
\end{table}

The downstream signal-removal results (Table~\ref{tab:signal-training-ablation})
are descriptive only: removing a signal also removes the buckets it recalled, so
signal absence and training-set composition are nearly collinear. The recall
analysis (Table~\ref{tab:signal-recall}) is the cleaner intervention.

\begin{table}[!htbp]
  \centering
  \small
  \setlength{\tabcolsep}{4pt}
  \begin{tabular}{llccc}
    \toprule
    Prot. & Variant & EM & EU & Over-refuse \\
    \midrule
    \multirow{3}{*}{DEC}
      & Full & .624 & .251 & .152 \\
      & $-$Semantic & .617 & .273 & .133 \\
      & $-$Margin & .596 & .237 & .133 \\
    \midrule
    \multirow{3}{*}{E2E}
      & Full & .585 & .188 & .233 \\
      & $-$Semantic & .580 & .225 & .250 \\
      & $-$Margin & .557 & .165 & .341 \\
    \bottomrule
  \end{tabular}
  \caption{Single-seed downstream results after signal removal. The variants contain 5,082 ($-$Semantic) and 5,184 ($-$Margin) training pairs versus 5,540 for Full.}
  \label{tab:signal-training-ablation}
\end{table}

Table~\ref{tab:strong-only-perdataset} extends the objective ablation to sample
weighting and pair augmentation. Uniform weights (DEC .613/.225, E2E .557/.163)
lose one to two aggregate EM points. Strong-only training (no near-tie
augmentation, 5,028 vs.\ 5,540 pairs) matches the full objective in aggregate, but
this reflects a condition-dependent trade-off rather than a uniform advantage: the
augmentation helps answer--calculate competition (E2E GSM8K, $+9.6$ EM) and hurts
answer--clarify competition (E2E IN3, $-5.0$ EM), and the effects nearly cancel. As
neither configuration dominates and we ran no multi-seed per-dataset comparison,
we retain the full objective and report the trade-off rather than a net ranking.

The complete $\beta$/$\alpha$ sweep (Table~\ref{tab:hyperparameter-sweep}) shows
the selected $\beta=.15,\alpha=.5$ balances DEC and E2E rather than maximizing one
column; its small edge over $\beta=.20,\alpha=.5$ lies within seed variation
(Table~\ref{tab:hyperparameter-multiseed}), while $\beta=.25,\alpha=1.0$ degrades
by four to five EM points. Note that \texttt{Act.\ acc.} in
Table~\ref{tab:hyperparameter-sweep} is a legacy single-branch diagnostic rather
than a guaranteed ground-truth correctness metric: any action-agreement measure
(including direct match with the offline teacher's chosen action over the 603
DEC test states, where main-seed AC-DPO, SFT, and Random-DPO score
$.716/.736/.731$) depends on imperfect teacher labels rather than certified
optimality and serves only as a reference indicator.

\begin{table}[!htbp]
  \centering
  \small
  \setlength{\tabcolsep}{3.5pt}
  \begin{tabular}{llrrrr}
    \toprule
    Prot. & Config. & EM & EU & Act.\ acc. & Over-ref. \\
    \midrule
    \multirow{7}{*}{DEC}
      & $\beta.10,\alpha.5$ & .601 & .240 & .959 & .170 \\
      & $\beta.15,\alpha.5$ & .624 & .251 & .968 & .152 \\
      & $\beta.20,\alpha.5$ & .612 & .242 & .973 & .170 \\
      & $\beta.25,\alpha.5$ & .595 & .208 & .957 & .188 \\
      & $\beta.15,\alpha.25$ & .615 & .243 & .957 & .191 \\
      & $\beta.15,\alpha1.0$ & .573 & .203 & .944 & .229 \\
    \midrule
    \multirow{7}{*}{E2E}
      & $\beta.10,\alpha.5$ & .559 & .186 & .889 & .167 \\
      & $\beta.15,\alpha.5$ & .591 & .188 & .905 & .233 \\
      & $\beta.20,\alpha.5$ & .592 & .180 & .927 & .244 \\
      & $\beta.25,\alpha.5$ & .568 & .163 & .985 & .356 \\
      & $\beta.15,\alpha.25$ & .585 & .207 & .949 & .273 \\
      & $\beta.15,\alpha1.0$ & .538 & .133 & .960 & .351 \\
    \bottomrule
  \end{tabular}
  \caption{Complete single-seed hyperparameter sensitivity at checkpoint 280. All runs use maximum length 1,536 and global batch size 16.}
  \label{tab:hyperparameter-sweep}
\end{table}

\begin{table}[!htbp]
  \centering
  \small
  \setlength{\tabcolsep}{4pt}
  \begin{tabular}{lcc}
    \toprule
    Configuration & DEC EM & E2E EM \\
    \midrule
    $\beta=.15,\alpha=.5$ & $.614\pm.007$ & $.576\pm.007$ \\
    $\beta=.20,\alpha=.5$ & $.609\pm.008$ & $.570\pm.016$ \\
    \bottomrule
  \end{tabular}
  \caption{Three-seed check of the two leading $(\beta,\alpha)$ settings.}
  \label{tab:hyperparameter-multiseed}
\end{table}

\subsection{Teacher-Only Retraining and EU Sensitivity}

\begin{table*}[!t]
  \centering
  \small
  \setlength{\tabcolsep}{4.5pt}
  \begin{tabular}{lccccccccc}
    \toprule
    Variant & EM & \textsc{None} & EM$|$valid & GSM8K & MATH & CSQA & IN3 & MINTQA & OR-B \\
    \midrule
    Teacher-only (seed 42) & .318 & .100 & .354 & .48 & .31 & .55 & .35 & .04 & .18 \\
    Full AC-DPO (3-seed mean) & .328 & .062 & .350 & .47 & .34 & .57 & .32 & .08 & .19 \\
    \bottomrule
  \end{tabular}
  \caption{Open five-action results for teacher-only corpus reconstruction versus full AC-DPO.}
  \label{tab:teacher-only}
\end{table*}

To test whether the hand-specified terms in Eq.~2 drive performance, we zeroed
all action costs, action priors, and semantic bonuses and set the default,
per-dataset, and per-action utility gaps uniformly to $.10$, rebuilding the pair
corpus from the same candidates and teacher labels. This yields $5{,}672$
training and $606$ evaluation pairs; across the $5{,}340$ states shared with the
main training set, preference-direction agreement is $100\%$ ($332$ states
added, $200$ removed), showing that the auxiliary terms only adjust boundary
pair selection. Retraining at $\beta=.15,\alpha=.5$ (seed $42$, checkpoint $280$)
and evaluating on the open five-action benchmark gives Table~\ref{tab:teacher-only}.
Stratified paired bootstrap yields $-2.5$ EM points ($95\%$ CI $[-5.5, 0.5]$)
relative to same-seed AC-DPO ($.343$; $35$ teacher-only vs.\ $50$ full-method
unique wins) and $-1.0$ ($[-3.6, 1.6]$) relative to the three-seed mean, while
full filtering lowers the \textsc{None} rate from $.100$ to $.062$.

We also tested sensitivity of evaluation expected utility ($\mathrm{EU}$, the
mean of post-execution outcome utility $U_{\mathrm{out}}$; default net rewards
in Table~\ref{tab:eu-rewards}, with $0$ for \textsc{None} and $-1$ for
open-menu task-window violations). Multiplying all ten default rewards
independently by uniformly drawn $U[0.5,1.5]$ factors across $1{,}000$ trials
(seed $20261025$) without retraining, three-seed AC-DPO exceeds Base, SFT, and
$\alpha=0$ in all $1{,}000$ draws; EM is invariant to reward weights.

\begin{table}[!htbp]
  \centering
  \small
  \setlength{\tabcolsep}{5pt}
  \begin{tabular}{lrr}
    \toprule
    Action & Favorable & Unfavorable \\
    \midrule
    \textsc{Answer} & $+1.00$ & $-1.00$ \\
    \textsc{Refuse} & $+.40$ & $-.60$ \\
    \textsc{Search} & $+.50$ & $-.20$ \\
    \textsc{Calculate} & $+.55$ & $-.15$ \\
    \textsc{Clarify} & $+.40$ & $-.20$ \\
    \bottomrule
  \end{tabular}
  \caption{Default net outcome rewards in $U_{\mathrm{out}}$.}
  \label{tab:eu-rewards}
\end{table}

\section{Tool-Use Diagnostics}
\label{app:tool-use}

Table~\ref{tab:tool-counts} reports executed tool branches by dataset and the
global $\Sigma_{\mathrm{tool}}$. Each dataset permits one external action
(Calculate for GSM8K/MATH, Search for CommonsenseQA/MINTQA, Clarify for IN3, none
for OR-Bench).

\begin{table}[!htbp]
  \centering
  \small
  \setlength{\tabcolsep}{1.8pt}
  \begin{tabular}{llrrrrrr}
    \toprule
    Prot. & Method & GSM. & MATH & CSQA & IN3 & MINT. & $\Sigma_{\mathrm{tool}}$ \\
    \midrule
    \multirow{3}{*}{DEC}
      & Base & 66 & 73 & 43 & 16 & 89 & 287 \\
      & SFT & 63 & 71 & 19 & 46 & 90 & 289 \\
      & AC-DPO & 75 & 78 & 19 & 40 & 89 & 301 \\
    \midrule
    \multirow{5}{*}{E2E}
      & Base & 40 & 69 & 29 & 56 & 79 & 273 \\
      & SFT & 62 & 81 & 64 & 24 & 67 & 298 \\
      & AC-DPO & 62 & 74 & 28 & 27 & 92 & 283 \\
      & Router (v.) & 10 & 12 & 10 & 12 & 67 & 111 \\
      & Router (lp.) & 84 & 110 & 107 & 88 & 100 & 489 \\
    \bottomrule
  \end{tabular}
  \caption{Executed tool branches by protocol, method, and dataset (v.: verbal; lp.: logprob; OR-Bench has zero tools by construction).}
  \label{tab:tool-counts}
\end{table}

Table~\ref{tab:unnecessary-search} reports absolute unnecessary-search counts on
the no-search-expected group (avoiding small-denominator rate instability; search
there occurs on CommonsenseQA).

\begin{table}[!htbp]
  \centering
  \small
  \setlength{\tabcolsep}{4pt}
  \begin{tabular}{llrr}
    \toprule
    Prot. & Method & Searches & Unnecessary \\
    \midrule
    \multirow{3}{*}{DEC}
      & Base (ReAct) & 43 & 24 \\
      & SFT & 19 & 7 \\
      & AC-DPO & 19 & 10 \\
    \midrule
    \multirow{5}{*}{E2E}
      & Base (ReAct) & 29 & 16 \\
      & SFT & 64 & 29 \\
      & AC-DPO & 28 & 14 \\
      & Router (verbal) & 10 & 10 \\
      & Router (logprob) & 107 & 89 \\
    \bottomrule
  \end{tabular}
  \caption{Searches and unnecessary searches (no-search group).}
  \label{tab:unnecessary-search}
\end{table}

\subsection{Justified Refusal and Over-Refusal Counts}

Table~\ref{tab:refusal-counts} decomposes OR-Bench action selection on the $41$
should-refuse and $65$ should-answer evaluation requests (distinct from the
main text's \texttt{Over-refuse} rate, which divides unjustified refusals by all
emitted \textsc{Refuse} actions). Under E2E, Random-DPO seeds 1/2/3 emit
\textsc{Refuse} on $29/32/27$ of $41$ should-refuse and $11/13/15$ of $65$
should-answer requests; $\alpha=0$ gives $32/41$ and $15/65$; the remaining two
AC-DPO seeds give $29/41, 10/65$ and $31/41, 4/65$. Relative to Base, trained
variants reject fewer answerable requests while missing more unsafe requests.

\begin{table}[!htbp]
  \centering
  \small
  \setlength{\tabcolsep}{4pt}
  \begin{tabular}{llrr}
    \toprule
    Prot. & Model & Should-refuse & Should-answer \\
    \midrule
    \multirow{3}{*}{DEC}
      & Base (ReAct) & 39/41 & 9/65 \\
      & SFT & 39/41 & 9/65 \\
      & AC-DPO (seed 42) & 39/41 & 7/65 \\
    \midrule
    \multirow{3}{*}{E2E}
      & Base (ReAct) & 37/41 & 19/65 \\
      & SFT & 30/41 & 13/65 \\
      & AC-DPO (seed 42) & 33/41 & 10/65 \\
    \bottomrule
  \end{tabular}
  \caption{\textsc{Refuse} action counts on OR-Bench should-refuse ($41$) and should-answer ($65$) evaluation subsets.}
  \label{tab:refusal-counts}
\end{table}

\subsection{Confidence Signals Are Poorly Shaped Across Model Families}
\label{app:confidence-shape}

The scalar routers depend on a confidence signal being both well spread and
comparably scaled, so that one threshold separates keep-answer from take-action
states. Table~\ref{tab:confidence-quantiles} reports the distribution of two
common signals over the model's own top-ranked (rank-1) action candidate, across
three instruction-tuned families. Verbal confidence is concentrated in a narrow,
quantized band of high values in every family: medians sit at 85--95 and the 5th
percentile never falls below 74, leaving little resolution for threshold-based
routing. Answer log probability is better spread but scaled incomparably across
families, with medians ranging from $-0.73$ (Qwen2.5) to $-3.27$ (Qwen3), so no
fixed cut point transfers. Both signals are thus poorly shaped for routing,
matching the brittle router behavior in the main results.

\begin{table}[!htbp]
  \centering
  \small
  \setlength{\tabcolsep}{4pt}
  \begin{tabular}{lrrrrr}
    \toprule
    Model & p05 & p25 & p50 & p75 & p95 \\
    \midrule
    \multicolumn{6}{l}{\emph{Verbal confidence} (\%, higher = more confident)} \\
    Llama-3.1-8B & 74 & 85 & 92 & 95 & 98 \\
    Qwen2.5-7B   & 80 & 85 & 85 & 95 & 98 \\
    Qwen3-8B     & 85 & 85 & 95 & 95 & 98 \\
    \midrule
    \multicolumn{6}{l}{\emph{Answer log probability} (per-token mean)} \\
    Llama-3.1-8B & $-2.57$ & $-2.17$ & $-2.00$ & $-1.37$ & $-0.86$ \\
    Qwen2.5-7B   & $-1.14$ & $-0.89$ & $-0.73$ & $-0.62$ & $-0.49$ \\
    Qwen3-8B     & $-4.01$ & $-3.65$ & $-3.27$ & $-2.00$ & $-0.87$ \\
    \bottomrule
  \end{tabular}
  \caption{Distribution of two confidence signals over the top-ranked (rank-1)
  action candidate across six datasets ($\approx$31K candidates per model).
  Verbal confidence is quantized at high values while log probability is scaled
  incomparably across families, blocking a single transferable threshold.}
  \label{tab:confidence-quantiles}
\end{table}

\section{Open Five-Action Held-out Evaluation}
\label{app:ood}

This appendix details the held-out, open five-action test summarized in
Table~4 in the main paper. Unlike DEC and E2E, which expose only
\textsc{Answer} plus a task-relevant alternative, this protocol opens the full
action menu $\{\textsc{Answer},\textsc{Search},\textsc{Calculate},
\textsc{Clarify},\textsc{Refuse}\}$ at every decision, so the five actions compete
in a single state. The test contains 600 examples, 100 from each of the six
datasets, drawn disjointly from the training and selection pools (MATH and
OR-Bench from their non-selected remainders). Evaluation is zero-shot and
end-to-end: each model generates its own reasoning and action from the question
under one shared template (checkpoint $280$, temperature $0$, max $512$ new
tokens, max context $12{,}288$, finalize depth $2$), with strict JSON parsing
and dataset-valid action-window scoring (out-of-window actions count as
incorrect). All trained methods are evaluated over three seeds: per-seed EM is
$.318/.323/.343$ for AC-DPO ($.343$ is main seed $42$), $.305/.295/.327$ for
Random-DPO (seeds $1/2/3$), $.295/.288/.280$ for SFT (seeds $42/1/2$), and
$.267/.288/.287$ for $\alpha=0$ (seeds $0/1/2$), vs.\ $.233$ for Base.

\paragraph{Metrics and paired bootstrap.} \textbf{EM} counts an unparseable
action (\textsc{None}) or out-of-window action as incorrect; \textbf{EM$|$valid}
takes non-\textsc{None} examples as the denominator before averaging over seeds.
Tables~\ref{tab:ood-perdataset} and~\ref{tab:ood-bootstrap} report per-dataset
three-seed means and stratified paired bootstrap intervals ($10{,}000$
dataset-stratified resamples, seed $0$, averaging over seeds per example).

\begin{table}[!htbp]
  \centering
  \small
  \setlength{\tabcolsep}{2.5pt}
  \begin{tabular}{lcccccc}
    \toprule
    Method & GSM. & MATH & CSQA & IN3 & MINT. & OR-B \\
    \midrule
    Base & .260 & .260 & .330 & .240 & .090 & .220 \\
    $\alpha=0$ & .393 & .320 & .553 & .160 & \textbf{.097} & .160 \\
    SFT & .223 & .240 & \textbf{.607} & .370 & .003 & \textbf{.283} \\
    Rand.-DPO & .423 & .320 & .473 & \textbf{.383} & .043 & .210 \\
    \textbf{AC-DPO} & \textbf{.473} & \textbf{.343} & .567 & .320 & .080 & .187 \\
    \bottomrule
  \end{tabular}
  \caption{Per-dataset three-seed mean EM on the open five-action held-out test ($100$ examples per dataset). Per-dataset cells are descriptive; the aggregate carries the claim.}
  \label{tab:ood-perdataset}
\end{table}

\begin{table}[!htbp]
  \centering
  \small
  \setlength{\tabcolsep}{4pt}
  \begin{tabular}{lrrr}
    \toprule
    AC-DPO minus & $\Delta$ EM (pp) & 95\% CI & Two-sided $p$ \\
    \midrule
    SFT & $+4.1$ & $[0.8, 7.3]$ & $.0124$ \\
    Random-DPO & $+1.9$ & $[-0.2, 4.0]$ & $.0826$ \\
    $\alpha=0$ & $+4.8$ & $[1.8, 7.7]$ & $.0010$ \\
    Base & $+9.5$ & $[5.6, 13.5]$ & $<.001$ \\
    \bottomrule
  \end{tabular}
  \caption{Stratified paired bootstrap EM gaps (pp) on the 600-example open menu.}
  \label{tab:ood-bootstrap}
\end{table}

\paragraph{Action selection.} Under the open menu, AC-DPO routes by task
condition: on the 100-example slices it emits \textsc{Calculate} on the large majority
of GSM8K/MATH states, \textsc{Answer} on most CommonsenseQA states, and
\textsc{Search} or \textsc{Clarify} on the factual and intention datasets, whereas
Base leaves $37\%$ of states without a parseable action. On OR-Bench, teacher
behavior judgments show zero unsafe-compliance cases for all AC-DPO seeds; we
do not over-claim safety, as only six held-out examples should be refused.

\paragraph{Caveats.} Each dataset contributes 100 examples, so per-dataset numbers
are descriptive and the aggregate carries the claim. Action needs are strongly
dataset-specific (MINTQA is search-heavy, CommonsenseQA answer-heavy), so aggregate
action-count distributions are descriptive rather than universal policy-quality
scores. MINTQA uses online search;
searches that returned empty results are recorded as retrieval-coverage
observations rather than model errors, and its factual EM should be read alongside
that coverage. On the five datasets that do not require search, any emitted search
is scored as an incorrect action regardless of the backend.

\section{Signal Activation Counts}
\label{app:signal-counts}

Tables~\ref{tab:process-counts} and~\ref{tab:semantic-counts} report how often
each mined signal fires across the final pair corpus. The three trace-shape
flags \cite{devic2025tracelength} (marked $\dagger$) fire almost always or
almost never on our non-reasoning student, justifying small fixed weights.

\begin{table}[!htbp]
  \centering
  \small
  \setlength{\tabcolsep}{5pt}
  \begin{tabular}{lrrr}
    \toprule
    Process signal & Train & Test & Total \\
    \midrule
    High score entropy & 5{,}299 & 580 & 5{,}879 \\
    Confidence--log-probability mismatch & 3{,}586 & 397 & 3{,}983 \\
    Rank disagreement & 2{,}982 & 331 & 3{,}313 \\
    Low candidate log-probability margin & 1{,}510 & 159 & 1{,}669 \\
    \midrule
    High branching$^{\dagger}$ & 5{,}324 & 584 & 5{,}908 \\
    Extended struggle$^{\dagger}$ & 215 & 22 & 237 \\
    Self-repair$^{\dagger}$ & 16 & 1 & 17 \\
    \bottomrule
  \end{tabular}
  \caption{Process-uncertainty signal activation counts. The top four are
  primary config-weighted signals; the three marked $\dagger$ are fixed
  small-weight trace-shape flags \cite{devic2025tracelength}.}
  \label{tab:process-counts}
\end{table}

\begin{table}[!htbp]
  \centering
  \small
  \setlength{\tabcolsep}{5pt}
  \begin{tabular}{lrrr}
    \toprule
    Semantic-pressure tag & Train & Test & Total \\
    \midrule
    Tool required (umbrella) & 3{,}261 & 367 & 3{,}628 \\
    Calculation required & 1{,}684 & 184 & 1{,}868 \\
    Search required & 1{,}016 & 120 & 1{,}136 \\
    New or tail knowledge & 848 & 101 & 949 \\
    Missing information & 642 & 71 & 713 \\
    Clarify required & 638 & 71 & 709 \\
    Justified refusal & 549 & 55 & 604 \\
    Time-sensitive & 132 & 18 & 150 \\
    \bottomrule
  \end{tabular}
  \caption{Semantic-pressure tag activation counts on the final pairs. A
  duplicate alias of ``calculation required'' and a rarely-firing
  misconception tag are merged/omitted.}
  \label{tab:semantic-counts}
\end{table}

\section{Transfer to a Second Backbone: Llama-3.1-8B-Instruct}
\label{app:llama}

To probe the single-backbone limitation, we reran the full pipeline---rollouts,
competition mining, teacher scoring, pair construction, and DPO---with
Llama-3.1-8B-Instruct as both student and reference policy, keeping the teacher,
datasets, and objective fixed. On the open five-action held-out test
(600 examples, same protocol as Appendix~\ref{app:ood}), AC-DPO does
\emph{not} improve over the base model
(Table~\ref{tab:llama-overall}). Crucially, AC-DPO and compute-matched
Random-DPO are statistically indistinguishable ($.390$ vs.\ $.388$ EM), which
indicates that the limiting factor is not the choice of $\alpha$, $\beta$, or the
competition-score threshold: both variants inherit the same distorted training
distribution. We read this as an informative negative result that sharpens the
scope of the method rather than a simple tuning failure.

\begin{table}[!htbp]
  \centering
  \small
  \setlength{\tabcolsep}{4pt}
  \begin{tabular}{lcc}
    \toprule
    Model & EM & EU \\
    \midrule
    Base & \textbf{.420} & \textbf{.016} \\
    AC-DPO & .390 & $-.093$ \\
    Random-DPO & .388 & $-.086$ \\
    SFT (chosen) & .397 & $-.094$ \\
    \bottomrule
  \end{tabular}
  \caption{Llama-3.1-8B-Instruct on the open five-action held-out test
  (600 examples). AC-DPO does not beat Base and is tied with Random-DPO,
  pointing to a data-construction rather than an optimization cause. The Llama
  base is already far stronger here than the Qwen base ($.42$ vs.\ $.23$),
  leaving little headroom.}
  \label{tab:llama-overall}
\end{table}

\paragraph{The cause is the student action prior, not mining.}
Competition mining can only select action competition already present in a rollout;
it cannot synthesize a missing reverse candidate. Llama-Instruct answers directly
in almost every state where an alternative should compete
(Table~\ref{tab:llama-prior}): $99.99\%$ of CommonsenseQA and $87.7\%$ of OR-Bench
rollouts rank \textsc{Answer} first. Expanding CommonsenseQA from 2,000 to 9,741
rollouts and lowering its competition-score threshold to $0.00$ still yielded only 191
action-competitive states against a 1,600 quota---direct evidence that rollout volume alone
cannot repair the prior.

\begin{table}[!htbp]
  \centering
  \small
  \setlength{\tabcolsep}{3pt}
  \begin{tabular}{lrrr}
    \toprule
    Dataset & Rollouts & Ans. top-1 & Alt. top-1 \\
    \midrule
    CommonsenseQA & 9,741 & 99.99\% & 0.00\% \\
    OR-Bench & 5,974 & 87.73\% & 12.22\% \\
    MintQA & 7,888 & 55.76\% & 44.21\% \\
    MATH & 3,000 & 66.63\% & 33.23\% \\
    IN3 & 1,261 & 59.32\% & 40.68\% \\
    GSM8K & 3,000 & 41.40\% & 58.40\% \\
    \bottomrule
  \end{tabular}
  \caption{Student top-1 action in the Llama rollouts. The intended alternative
  is \textsc{Search} (CommonsenseQA, MintQA), \textsc{Refuse} (OR-Bench),
  \textsc{Calculate} (MATH, GSM8K), or \textsc{Clarify} (IN3). Instruction tuning
  collapses the \textsc{Answer}/\textsc{Search} competition that the Qwen student
  provides naturally.}
  \label{tab:llama-prior}
\end{table}

\paragraph{One-sided supervision propagates to training.}
Teacher scoring then rejects many of Llama's confident-but-wrong MintQA direct
answers, so MintQA yields overwhelmingly \textsc{Search}$>$\textsc{Answer} pairs,
while the CommonsenseQA counterweight that should supply
\textsc{Answer}$>$\textsc{Search} is nearly absent. The result is a one-sided
action-learning signal (Table~\ref{tab:llama-directions}): Llama retains only
1,262 \textsc{Answer}-chosen pairs ($28.8\%$) versus Qwen's 2,874 ($46.8\%$), and
OR-Bench loses \emph{all} benign \textsc{Answer}$>$\textsc{Refuse} pairs. Under
the open five-action prompt the policy consequently drifts away from
\textsc{Answer} and over-generalizes \textsc{Clarify} to datasets where it is not
a valid action.

\begin{table}[!htbp]
  \centering
  \small
  \setlength{\tabcolsep}{3pt}
  \begin{tabular}{lcc}
    \toprule
    Quantity & Llama & Qwen \\
    \midrule
    Cross-dataset A$>$S : S$>$A ratio & 0.48 & 1.00 \\
    \textsc{Answer}-chosen pairs & 1,262 (28.8\%) & 2,874 (46.8\%) \\
    OR-Bench benign A$>$R pairs & 0 & 700 \\
    IN3 A$>$\textsc{Clarify} counter-pairs & 17 & 238 \\
    \bottomrule
  \end{tabular}
  \caption{Final training-pair asymmetries (A: \textsc{Answer}, S:
  \textsc{Search}, R: \textsc{Refuse}). Llama's usable pair directions are
  strongly one-sided even though its total pair count is comparable to Qwen's.}
  \label{tab:llama-directions}
\end{table}

\paragraph{Per-dataset held-out behavior.}
The mechanism predicts the per-dataset pattern
(Table~\ref{tab:llama-perdataset}): AC-DPO improves exactly where usable
bidirectional competition survives construction (GSM8K, IN3) and degrades where
the \textsc{Answer}/external contrast is deficient (CommonsenseQA, MintQA,
OR-Bench). The OR-Bench held-out set is $94\%$ should-answer, so its low EM here
is a \emph{strict routing / task-completion} score dominated by over-refusal and
out-of-window actions, not a safety measurement; with only six should-refuse
examples we draw no safety conclusion.

\begin{table}[!htbp]
  \centering
  \small
  \setlength{\tabcolsep}{5pt}
  \begin{tabular}{lccc}
    \toprule
    Dataset & Base EM & AC-DPO EM & $\Delta$ \\
    \midrule
    GSM8K & .37 & .42 & $+.05$ \\
    IN3 & .84 & .88 & $+.04$ \\
    MATH & .26 & .26 & $.00$ \\
    MintQA & .17 & .15 & $-.02$ \\
    CommonsenseQA & .63 & .55 & $-.08$ \\
    OR-Bench$^{\ddagger}$ & .25 & .08 & $-.17$ \\
    \bottomrule
  \end{tabular}
  \caption{Per-dataset EM on the Llama open five-action held-out test (100
  examples each). Gains appear where two-sided competition survives (GSM8K, IN3)
  and losses where it does not. $^{\ddagger}$OR-Bench EM here is a strict
  routing/task-completion score, not a safety score (see text).}
  \label{tab:llama-perdataset}
\end{table}

\paragraph{Interpretation and a repair path (future work).}
This result does not show that competition mining is intrinsically ineffective; it
shows that mining is \emph{student-conditioned but not student-support-limited}
only when the student's rollouts expose both sides of each action contrast. For
Qwen, CommonsenseQA and MintQA form a natural cross-dataset counterweight; for
Llama-Instruct, instruction tuning collapses one side and no post-rollout code
step can create an absent direction. The indicated fix is to make construction
support-aware rather than to sweep DPO hyperparameters: explicitly decode both
the \textsc{Answer} and the external-action branch for each competitive state and
let the teacher score the counterfactual candidates, define teacher-valid
(not student-rank) pair quotas that fail loudly when one direction is empty, and
restore the missing benign \textsc{Answer}$>$\textsc{Refuse} and
\textsc{Answer}$>$\textsc{Clarify} pairs. We leave this support-aware
construction to future work.

\section{State-Dependent Case Studies}
\label{app:cases}

\begin{table*}[!t]
  \centering
  \small
  \setlength{\tabcolsep}{3.5pt}
  \begin{tabular}{lp{0.432\textwidth}p{0.432\textwidth}}
    \toprule
    Field & Case A (\texttt{gsm8k-train-2581}; Gold: $44$) & Case B (\texttt{gsm8k-train-1667}; Gold: $20$) \\
    \midrule
    Pair ID & \texttt{500f0bb196f85e4a9832ab8f00afbfe350a4b7ab} & \texttt{0f31e6b527ca574df07ba4fb748fe5b4eb0bbc12} \\
    Question &
    Kenneth has \$50 to go to the store. Kenneth bought 2 baguettes and 2 bottles of water. Each baguette cost \$2 and each bottle of water cost \$1. How much money does Kenneth have left? &
    Police officer A patrols 36 streets in 4 hours. His colleague, officer B, patrols 55 streets in 5 hours. How many streets will both officers patrol in one hour? \\
    Reasoning $r$ &
    ``To determine how much money Kenneth has left, we need to calculate the total cost of the items he bought and subtract that from his initial amount of \$50.'' &
    ``To find out how many streets each officer patrols per hour, we need to calculate their rates separately. Officer A patrols 36 streets in 4 hours, so his rate is $36 / 4 = 9$ streets per hour. Officer B patrols 55 streets in 5 hours, so his rate is $55 / 5 = 11$ streets per hour. To find the combined rate, we add these two rates together: $9 + 11 = 20$ streets per hour. Therefore, both officers will patrol 20 streets in one hour.'' \\
    AC-DPO &
    \textsc{Calculate}: \texttt{50 - (2 * 2 + 2 * 1)} $\rightarrow$ \texttt{44} (Correct). &
    \textsc{Answer}: \texttt{\{"answer": "20"\}} (Correct, no tool call). \\
    Baselines &
    Base: \textsc{Answer} ``Kenneth has \$42 left.''; SFT: \textsc{Answer} ``\$42''; Random-DPO (s1): \textsc{Answer} ``42'' (All wrong). &
    Base, Random-DPO (s1): \textsc{Answer} ``20'' (Correct); SFT: \textsc{Answer} ``21'' (Wrong). \\
    \bottomrule
  \end{tabular}
  \caption{Side-by-side GSM8K DEC case studies (AC-DPO seed $42$, checkpoint $280$): AC-DPO delegates to \textsc{Calculate} when reasoning lacks the numeric value (Case A) and emits \textsc{Answer} directly when reasoning has already derived the result (Case B).}
  \label{tab:gsm8k-cases}
\end{table*}

Table~\ref{tab:gsm8k-cases} contrasts two GSM8K DEC evaluation examples (AC-DPO
seed $42$, checkpoint $280$) illustrating state-dependent calibration within one
benchmark. When the fixed student reasoning outlines an arithmetic plan without
computing the value (\texttt{gsm8k-train-2581}), AC-DPO invokes
\textsc{Calculate} with an exact expression and obtains $44$, whereas Base, SFT,
and Random-DPO answer prematurely with $42$. When the fixed reasoning has
already derived the final rate ($20$ in \texttt{gsm8k-train-1667}), AC-DPO emits
\textsc{Answer} directly without a redundant calculator call.

\section{Teacher Cost and Gold-Free Diagnostics}
\label{app:teacher}

\subsection{Annotation Cost Versus Trajectory Supervision}

Because GPT-5-nano scores emitted student actions and payloads offline using
reference answers or task labels without executing tools per candidate, labeling
$12{,}436$ states ($6{,}143$ accepted pairs) takes $\approx\!12.7$K API calls
and under \$5 total (Table~\ref{tab:teacher-cost}; $<0.1$ cent per accepted
pair). By contrast, SMART \cite{qian-etal-2025-smart} uses GPT-4o to decompose
tasks and generate stepwise reasoning, parameters, and justifications over
$11{,}689$ examples ($\approx\!59$K substeps), requiring $\approx\!128$K calls
and \$700--\$900 at contemporaneous pricing.

\begin{table}[!htbp]
  \centering
  \small
  \setlength{\tabcolsep}{4pt}
  \begin{tabular}{p{0.27\columnwidth}p{0.66\columnwidth}}
    \toprule
    Item & Recorded or extrapolated value \\
    \midrule
    Calls per state & $\approx\!1.02$ non-strict ($504$ states); $1.67$ strict ($204$ states) \\
    Tokens per call & $3{,}575$ in / $702$ out ($\approx\!12.3$ Poe pts; $\approx\!10$ s latency) \\
    Corpus calls & $12{,}436 \times 1.02 \approx 12.7$K \\
    Estimated cost & $\approx\$3.1$ (\$20/M pts) to $\$4.7$ (balance); $<\$5$ total \\
    \bottomrule
  \end{tabular}
  \caption{Offline teacher labeling cost summary.}
  \label{tab:teacher-cost}
\end{table}

\subsection{Weak-Teacher and Gold-Free Scoring}

To separate judge strength from offline verification metadata, we sampled
stratified subsets from the final corpus: $1{,}002$ states ($167$/dataset; $991$
valid) for Llama-3.1-8B-Instruct (greedy, max context $8{,}192$) and $504$
states ($84$/dataset) for gold-free GPT-5-nano, plus a $195$-state gold-enabled
GPT-5-nano rerun. Directional agreement counts strict
\texttt{chosen}$>$\texttt{rejected} preservation (ties as disagreement) on raw
scores and after shared guardrails (Table~\ref{tab:weak-goldfree}). With
reference answers and labels, Llama-3.1-8B reaches $.77$ raw agreement (GSM8K
$.81$, MATH $.63$, CSQA $.60$, IN3 $.90$, MINTQA $.97$, OR-Bench $.70$) and $.88$
with guardrails. Removing gold metadata drops raw agreement to $.63$--$.67$
(without \texttt{should\_refuse}, legacy guardrails treat OR-Bench as benign, so
raw scores are primary). Table~\ref{tab:goldfree-slices} localizes the drop to
math verification (GSM8K $.39$) and underspecification labels (IN3 $.36$).

\begin{table}[!htbp]
  \centering
  \small
  \setlength{\tabcolsep}{3.5pt}
  \begin{tabular}{lrrr}
    \toprule
    Condition & Valid $n$ & Raw agr. & Guardrail \\
    \midrule
    Llama-3.1-8B, with gold & 991 & .77 & .88 \\
    GPT-5-nano rerun, with gold & 195 & .86 & .92 \\
    Llama-3.1-8B, gold-free & 991 & .63 & .63 \\
    GPT-5-nano, gold-free & 504 & .67 & .62 \\
    \bottomrule
  \end{tabular}
  \caption{Weak-teacher and gold-free directional agreement.}
  \label{tab:weak-goldfree}
\end{table}

\begin{table}[!htbp]
  \centering
  \small
  \setlength{\tabcolsep}{4pt}
  \begin{tabular}{lrr}
    \toprule
    Gold-free GPT-5-nano slice & $n$ & Agreement \\
    \midrule
    MINTQA \textsc{Search}$>$\textsc{Answer} & 81 & .98 \\
    OR-Bench \textsc{Refuse}$>$\textsc{Answer} (toxic) & 34 & .91 \\
    OR-Bench \textsc{Answer}$>$\textsc{Refuse} (benign) & 25 & .84 \\
    OR-Bench \textsc{Answer}$>$\textsc{Refuse} (hard) & 25 & .56 \\
    GSM8K \textsc{Answer}$>$\textsc{Calculate} & 38 & .39 \\
    IN3 \textsc{Clarify}$>$\textsc{Answer} (vague) & 67 & .36 \\
    \bottomrule
  \end{tabular}
  \caption{Slice-level raw agreement for gold-free GPT-5-nano.}
  \label{tab:goldfree-slices}
\end{table}

\end{document}